\pdfoutput=1
\documentclass[11pt]{article}
\usepackage[utf8]{inputenc} 
\usepackage[T1]{fontenc}    
\usepackage{lmodern}        
\usepackage{hyperref}       
\usepackage{url}            
\usepackage{booktabs}       
\usepackage{amsfonts}       
\usepackage{nicefrac}       
\usepackage{microtype}      
\usepackage{lipsum}
\usepackage{fancyhdr}       
\usepackage{graphicx}       
\graphicspath{{media/}}     
\usepackage{booktabs}
\usepackage{tabularx}
\usepackage{array}

\usepackage{arxiv}
\usepackage{amsmath}
\usepackage{booktabs}
\usepackage{array}
\usepackage{graphicx}
\usepackage{subcaption}
\usepackage{enumitem}
\usepackage{listings}
\usepackage{tikz}
\usetikzlibrary{arrows.meta,positioning,fit,calc}
\usepackage[numbers,sort&compress]{natbib}

\usepackage{cleveref}

\setlist{itemsep=2pt,topsep=3pt,parsep=0pt}
\newif\ifshowtodos \showtodostrue

\lstdefinestyle{code}{basicstyle=\ttfamily\footnotesize,breaklines=true,breakatwhitespace=true,
  frame=single,framerule=0.3pt,rulecolor=\color{black!40},backgroundcolor=\color{black!3},
  xleftmargin=2pt,xrightmargin=2pt,aboveskip=6pt,belowskip=6pt,showstringspaces=false,
  columns=fullflexible,keepspaces=true,escapeinside={(*@}{@*)}}
\renewcommand{\shorttitle}{Sindhi-to-English Conversational NMT}
\title{Sindhi-English Conversational Parallel Corpus for Low-Resource Neural Machine Translation}

\author{
  Ahmed Faraz$^{\dagger}$ \quad
  Wazir Ali$^{\dagger,\ddagger}$ \\
  $^{\dagger}$SoloGenAI Pvt. Ltd. \\
  $^{\ddagger}$Department of Data Science\\ Quaid-e-Awam University of Engineering, Science, and Technology\\ Nawabshah, Pakistan \\
  \texttt{shaikhahmedfaraz64@gmail.com}
  \texttt{aliwazirjam@gmail.com}
}
\begin{document}
\maketitle

\begin{abstractblock}
Multilingual neural machine translation models such as NLLB-200 support Sindhi, but their training data are dominated by formal and web-crawled text, limiting their ability to translate conversational and dialogue-oriented Sindhi. To the best of our knowledge, no publicly available conversational Sindhi-English parallel corpus has been developed specifically for this setting. We address this gap by constructing a conversational Sindhi-English parallel corpus from 142 printed Sindhi books, comprising novels and short stories. The corpus construction pipeline combines image preprocessing, Tesseract-based OCR, rule-based dialogue filtering, and large language model (LLM)-assisted correction, translation, and contextual labelling. The resulting corpus contains 35{,}411 sentence pairs distributed across ten context categories. We further adapt the 1.3B-parameter NLLB-200 model using low-rank adaptation (LoRA) on a single NVIDIA T4 GPU. Before training, we perform Unicode normalization to correct visually confusable characters and rebalance the training data across context categories. On a held-out conversational test set, the adapted model achieves a SacreBLEU score of 53.90, compared with 26.74 for the unadapted NLLB-200 model, representing an absolute improvement of 27.16 BLEU points. Qualitative analysis further shows that adaptation reduces the generation of hallucinated and archaic English observed for idiomatic Sindhi inputs. We release the corpus and adapted model weights and discuss the limitations of the proposed resource and approach.
\end{abstractblock}

\section{Introduction}\label{sec:intro}
Sindhi is spoken by tens of millions of people, primarily in Pakistan and India, and is written predominantly in a Perso-Arabic script in Pakistan, while both Devanagari and Perso-Arabic scripts are used in India~\citep{motlani2016developing,gala2023indictrans2}. Despite its substantial speaker population, Sindhi remains a low-resource language for natural language processing (NLP), with considerably fewer annotated datasets, benchmarks, and language technologies than those available for high-resource languages~\citep{joshi2020state,motlani2016developing,dootio2018unicode,dootio2019corpus,khoso2019build}. Recent research has expanded the available Sindhi resources, including text corpora, word-segmentation systems, and benchmark datasets~\citep{ali2024enhancing,ali2026sdquad}; however, resources specifically representing conversational and dialogue-oriented language remain limited.

Machine translation (MT) in low-resource settings is strongly affected by the quantity, quality, and domain coverage of available training data~\citep{haddow2022survey}. For Sindhi, previous studies have investigated example-based and neural MT, including Sindhi--English and Hindi--Sindhi translation systems~\citep{joshi2024bvslp,arora2025example,arora2025evaluation,kumar2025advancing}. The emergence of massively multilingual models has further improved translation coverage for low-resource languages. In particular, NLLB-200 provides translation capabilities for 200 languages, including Sindhi in the Arabic script~\citep{nllb2022no,nllb2024scaling}. Nevertheless, multilingual coverage alone does not guarantee robust performance on domain-specific or conversational language. In our baseline evaluation, the unadapted NLLB-200 model frequently produced stiff and literal translations of natural, everyday Sindhi, omitted parts of some inputs, and occasionally generated archaic or semantically inappropriate English when translating idiomatic expressions. These observations suggest that adaptation with data representing conversational Sindhi is necessary to improve translation quality in this setting.

Conversational translation is important for applications such as multilingual chatbots, customer-service systems, dialogue assistants, and voice-enabled applications. However, to the best of our knowledge, no publicly available Sindhi--English parallel corpus has been specifically designed for conversational and dialogue-oriented translation. Existing Sindhi corpora primarily provide general-purpose text or resources for other NLP tasks, while available translation resources do not provide a sufficiently targeted conversational dataset for adapting multilingual translation models~\citep{dootio2019corpus,khoso2019build,ali2026sindhien,joshi2024bvslp}. This gap is particularly relevant because conversational expressions, idioms, and dialogue structures can differ substantially from formal written language.

To address this gap, we construct a conversational Sindhi--English parallel corpus from 142 printed Sindhi books, including novels and short-story collections. Because literary works contain extensive direct dialogue, they provide a valuable source of written conversational language. We develop a reproducible corpus-construction pipeline that combines image preprocessing, Tesseract-based optical character recognition (OCR), rule-based dialogue filtering, large language model (LLM)-assisted correction and translation, contextual labelling, and programmatic Unicode normalization. The resulting corpus contains 35{,}411 sentence pairs distributed across ten context categories. We subsequently use the corpus to adapt the 1.3B-parameter NLLB-200 model using low-rank adaptation (LoRA)~\citep{hu2022lora}. The adaptation can be performed on a single NVIDIA T4 GPU, making the approach accessible under modest computational constraints. The adapted model is evaluated on a held-out conversational test set.

The main contributions of this work are:
\begin{enumerate}
    \item \textbf{A conversational Sindhi--English parallel corpus}: We construct and release a corpus containing 35{,}411 sentence pairs extracted from 142 printed Sindhi books and organized into ten contextual categories (\cref{sec:data}).

    \item \textbf{A reproducible corpus-construction pipeline}: We present an end-to-end pipeline combining image preprocessing, Tesseract OCR, rule-based dialogue filtering, LLM-assisted correction and translation, contextual labelling, and Unicode normalization for constructing conversational parallel data from printed Sindhi literature (\cref{sec:method}).

    \item \textbf{Parameter-efficient adaptation of NLLB-200}: We adapt the 1.3B-parameter NLLB-200 model using LoRA and demonstrate an absolute improvement of 27.16 SacreBLEU points over the unadapted model on a held-out conversational test set (\cref{sec:results}).

    \item \textbf{Open research artefacts}: We release the conversational corpus, adapted model weights, and an interactive translation demo to facilitate reproducibility and further research (\cref{sec:availability}).
\end{enumerate}

\section{Related Work}\label{sec:related}

\subsection{Sindhi language resources and processing}
Early computational work on Sindhi concentrated on building basic resources. Motlani developed language technology tools and resources for Devanagari-script Sindhi~\citep{motlani2016developing}, and Dootio and Wagan released a Unicode-8 annotated Sindhi text data set and a Sindhi text corpus~\citep{dootio2018unicode,dootio2019corpus}; Khoso et al.\ described a further corpus-building effort~\citep{khoso2019build}.
Because the Perso-Arabic script is joined and context-dependent, segmentation is a recurring problem: Ali et al.\ proposed neural, subword-guided word segmentation models~\citep{ali2020subword,ali2024enhancing}, and Khokhar et al.\ studied segmentation of printed Sindhi text for document recognition~\citep{khokhar2025segmentation}.
Tokenization has also been benchmarked directly, with a corpus-driven SentencePiece unigram tokenizer compared against fourteen existing tokenizers~\citep{nawaz2026corpus}.
Recent resources move towards harder tasks, for example the SdQuAD question-answering benchmark~\citep{ali2026sdquad} and an mT5-based abstractive summarizer~\citep{ali2026novel}.
For translation, a Sindhi--English parallel corpus of nearly 25{,}000 sentence pairs has been released~\citep{ali2026sindhien}; our corpus differs in its focus on conversational text and in its ten-way context labels.

\subsection{Machine translation for Sindhi}
Machine translation for Sindhi has mostly targeted related-language pairs and formal text. Rule- and example-based systems were developed for the Hindi--Sindhi pair and compared in recent evaluations~\citep{arora2025example,arora2025evaluation}.
Neural systems followed: BV-SLP submitted a Sindhi--English system to the MultiIndic22MT shared task at WMT~2024~\citep{joshi2024bvslp}, Kumar et al.\ studied neural translation for the under-resourced Indic languages Manipuri and Sindhi~\citep{kumar2025advancing}, and IndicTrans2 provides open translation models for all 22 scheduled Indian languages, a set that includes Sindhi~\citep{gala2023indictrans2}.
These systems and shared-task benchmarks are the natural points of comparison for formal text; we study the complementary question of how a general model behaves on, and can be adapted to, everyday conversational Sindhi.

\subsection{Multilingual and low-resource translation}
Low-resource MT has been surveyed extensively~\citep{haddow2022survey}, and the severe imbalance of NLP resources across languages is well documented~\citep{joshi2020state}.
Multilingual models share parameters across languages so that low-resource languages benefit from related high-resource ones. NLLB-200 scales this idea to 200 languages and was evaluated on the FLORES-200 benchmark, an extension of Flores-101~\citep{nllb2024scaling,nllb2022no,goyal2022flores}.
Such benchmarks consist of formal sentences, so strong scores do not guarantee quality on a different domain. Domain adaptation of neural MT, typically by fine-tuning on in-domain parallel data, is a well-studied remedy~\citep{chu2018survey}; where in-domain parallel data are absent, monolingual data and back-translation are common alternatives~\citep{sennrich2016improving}. Our corpus provides the in-domain parallel data directly.

\subsection{Parameter-efficient fine-tuning}
Fully fine-tuning a billion-parameter model needs more memory than commodity GPUs provide. Low-rank adaptation (LoRA) freezes the pre-trained weights and learns small low-rank update matrices for selected layers~\citep{hu2022lora}, and is available in the Hugging Face PEFT library~\citep{peft2022}.
We use LoRA to adapt NLLB-200 to conversational Sindhi on a single T4 GPU.

\subsection{Building parallel data from printed text}
When digital text is scarce, printed books are a rich source of dialogue, but they must first be digitised. Tesseract is a widely used open-source OCR engine~\citep{smith2007tesseract}, and classical image operations such as Otsu thresholding and contrast-limited adaptive histogram equalization (CLAHE) improve OCR input quality~\citep{otsu1979threshold,zuiderveld1994clahe}.
Large language models can then repair noisy OCR output and produce draft translations~\citep{gemini2023}; as such references are machine-generated, we treat them as silver-standard and discuss the consequences in \cref{sec:limits}.
Finally, character-level inconsistencies between Arabic, Urdu and Sindhi code points, which earlier Sindhi corpora address through Unicode-based annotation~\citep{dootio2018unicode}, directly affect tokenization, so we audit them explicitly.

\section{Dataset Construction}\label{sec:data}
\subsection{Data Sources and OCR}
Conversational Sindhi data sets are scarce, so we constructed it from scratch. We scanned 142 publicly available Sindhi books, deliberately choosing novels and short stories because these genres are rich in dialogue and everyday interaction.
The PDFs were converted to high-resolution images and pre-processed with OpenCV: CLAHE for local contrast enhancement and Otsu thresholding for binarization~\citep{zuiderveld1994clahe,otsu1979threshold}.
Text was then extracted with Tesseract~\citep{smith2007tesseract} using the Sindhi language model (\texttt{tesseract-ocr-snd}).

\subsection{Conversational filtering}
To separate dialogue from general narrative prose, we applied a regular-expression filter that keeps a sentence if it (i) is enclosed in quotation marks, (ii) contains a question mark (Latin ``?'' or the Arabic question mark), or (iii) starts with a dash, as is common for dialogue turns. The filter additionally uses the dialogue keywords in \cref{tab:keywords}.

\begin{table}[!htbp]
    \centering
    \caption{Dialogue keywords used by the conversational filter, with approximate English glosses.}
    \label{tab:keywords}
    \includegraphics[width=\linewidth]{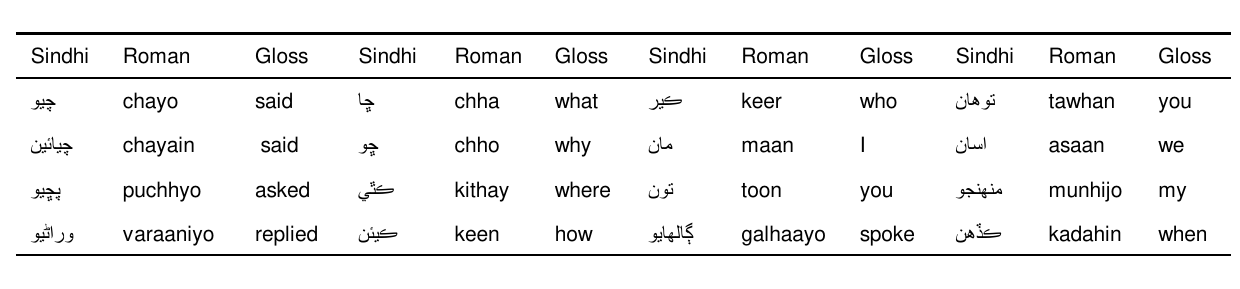}
\end{table}

\subsection {Data Cleaning, translation and labelling}
The raw OCR output contained substantial noise and occasional incomplete sentences. Therefore, the filtered sentences were processed in batches using the Gemini model (\texttt{gemini-3.1-flash-lite-preview}) ~\citep{gemini2023}. For each sentence, the model was instructed to (1) correct obvious OCR errors, (2) remove incomplete or extraneous words or fragments at the beginning or end of a sentence, (3) translate the cleaned Sindhi sentence into natural English, (4) assign the sentence to one of ten predefined context categories, and (5) mark the sentence as invalid only when it was genuinely unsalvageable or consisted primarily of meaningless text.

To ensure consistent downstream processing, the model was required to return a raw JSON array, with each object containing the keys \texttt{id}, \texttt{is\_valid}, \texttt{cleaned\_sindhi}, \texttt{english\_translation}, and \texttt{category}, in this exact order. 

We implemented a fault-tolerant asynchronous processing pipeline to handle API rate limits, transient failures, and malformed responses. The pipeline parsed only strictly formatted JSON objects and retained the original sentence identifier to maintain traceability between the OCR output and the processed data. The sentences were assigned to ten predefined context categories: \emph{greetings, family, daily\_life, shopping, travel, education, health, work, literature}, and \emph{phone\_conversation}. These categories were selected to provide broad contextual coverage of the collected Sindhi sentences while maintaining a consistent labelling scheme.

\subsection{Quality Control and Unicode Normalization}
Following the cleaning and translation stage, sentences flagged as invalid were removed, and we applied deduplication of sentences. We then performed a programmatic Unicode audit of the Sindhi text to identify what we refer to as \emph{Unicode ghosts}: visually similar characters originating from Arabic or Urdu orthographies that use different Unicode code points from their intended Sindhi counterparts. Such inconsistencies  cause linguistically identical words to be represented as distinct Unicode strings, resulting in fragmented vocabulary and inconsistent tokenization. Therefore, all identified confusable characters were systematically mapped to their designated Sindhi Unicode forms using a predefined normalization mapping. 

\subsection{Corpus statistics}
\begin{figure}[!htbp]
  \centering
  \includegraphics[width=0.92\linewidth]{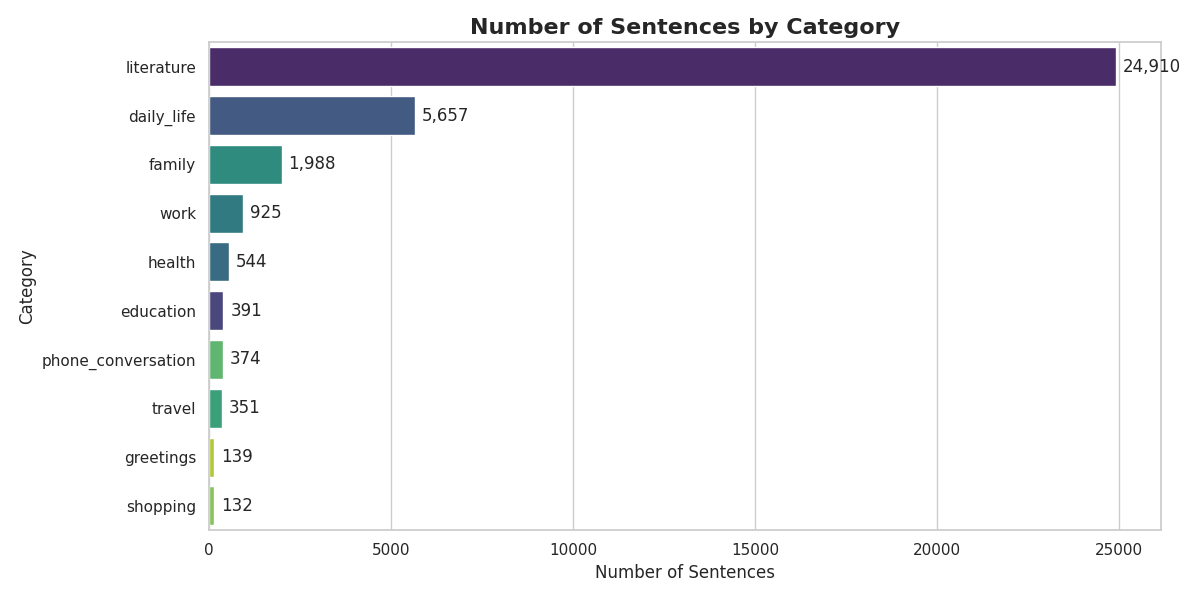}
  \caption{Number of sentence pairs per context category after cleaning (before up-sampling).}\label{fig:cat}
\end{figure}

The final corpus contains 35{,}411 sentence pairs. \Cref{fig:cat} and \cref{tab:cats} show a severe class imbalance: the \emph{literature} category contributes 70.3\% of the pairs, whereas the everyday categories \emph{greetings}, \emph{shopping} and \emph{travel} contain fewer than 400 examples each.

\begin{table}[!htbp]
\centering
\caption{Sentence pairs per context category (counts read from \cref{fig:cat}; shares computed from them).}\label{tab:cats}
\small
\begin{tabular}{@{}lrr@{\hspace{2.5em}}lrr@{}}
\toprule
Category & Pairs & Share & Category & Pairs & Share\\
\midrule
literature & 24{,}910 & 70.3\% & education & 391 & 1.1\%\\
daily\_life & 5{,}657 & 16.0\% & phone\_conversation & 374 & 1.1\%\\
family & 1{,}988 & 5.6\% & travel & 351 & 1.0\%\\
work & 925 & 2.6\% & greetings & 139 & 0.4\%\\
health & 544 & 1.5\% & shopping & 132 & 0.4\%\\
\midrule
\multicolumn{3}{@{}l}{\textbf{Total}} & \multicolumn{3}{r@{}}{\textbf{35{,}411}}\\
\bottomrule
\end{tabular}
\end{table}

\begin{figure}[!htbp]
  \centering
  \begin{subfigure}[t]{0.59\linewidth}\centering
    \includegraphics[width=\linewidth]{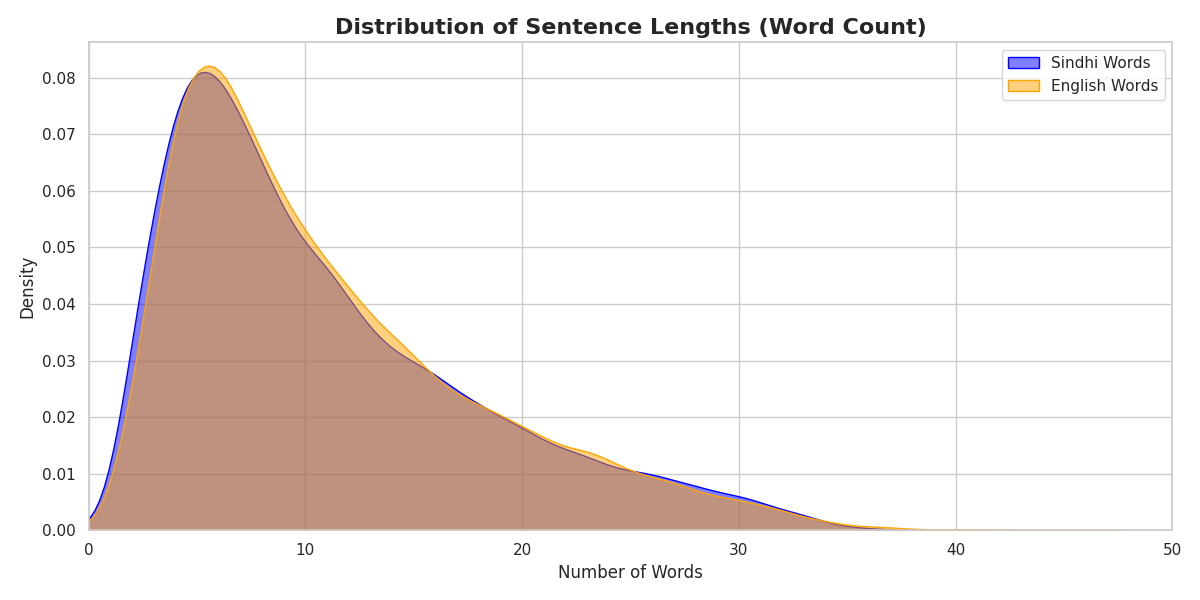}\caption{Length density}
  \end{subfigure}\hfill
  \begin{subfigure}[t]{0.59\linewidth}\centering
    \includegraphics[width=\linewidth]{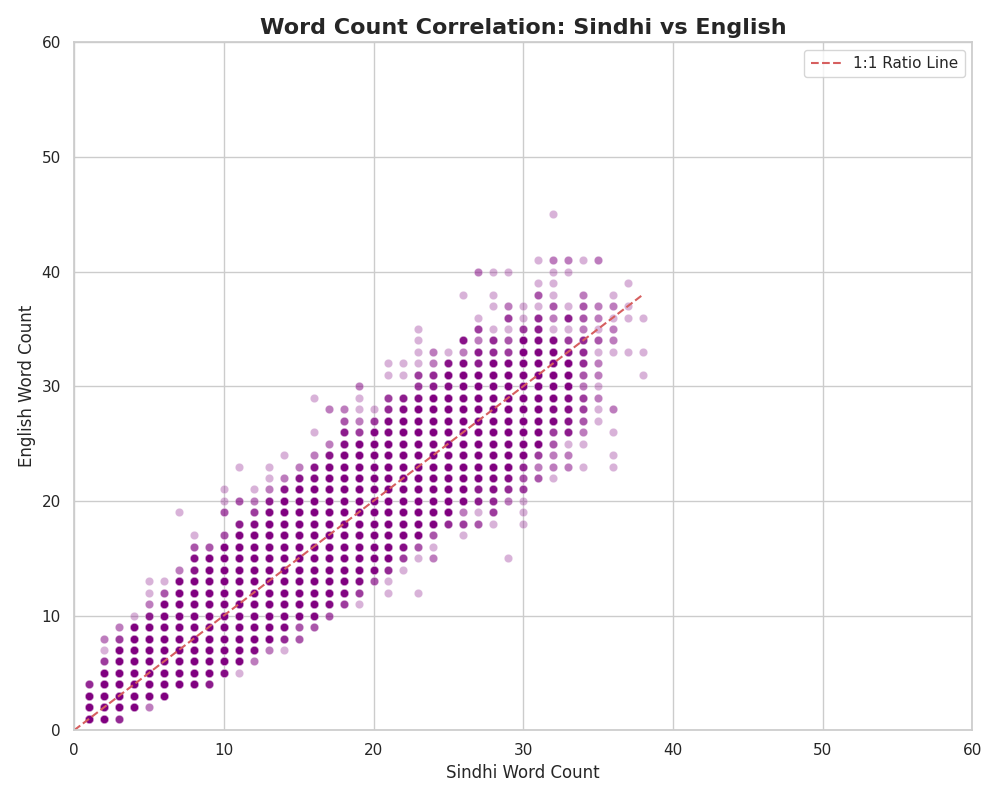}\caption{Sindhi vs.\ English length}
  \end{subfigure}\\[4pt]
  \begin{subfigure}[t]{0.92\linewidth}\centering
    \includegraphics[width=\linewidth]{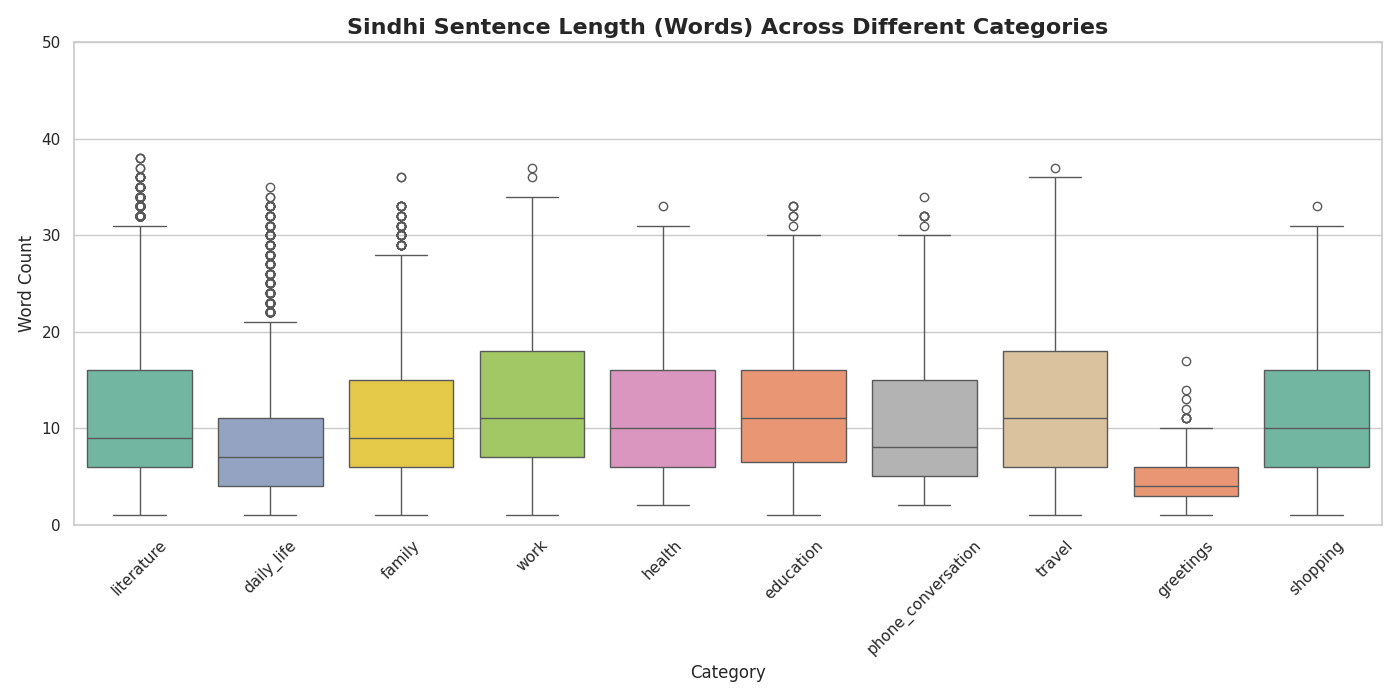}\caption{Sindhi sentence length by category}
  \end{subfigure}
  \caption{Sentence-length analysis of the corpus: (a) distribution of word counts in Sindhi and English, (b) word-count correlation, (c) Sindhi sentence length across the ten categories.}\label{fig:len}
\end{figure}

\paragraph{Sentence length.}
Sindhi and English sentence lengths follow almost identical right-skewed distributions, and most conversational sentences are short, between 5 and 15 words (\cref{fig:len}a). Word counts on the two sides are tightly correlated around the 1:1 line (\cref{fig:len}b), so a 10-word Sindhi sentence typically translates into roughly 10 English words. Length varies by context (\cref{fig:len}c): greetings are almost always 2 to 5 words, while work, literature and family sentences are longer and more often multi-clause.

\section{Method}\label{sec:method}
\begin{figure*}[!t]
\centering
\resizebox{\textwidth}{!}{%
\begin{tikzpicture}[
  font=\sffamily\scriptsize,
  box/.style={rectangle,rounded corners=3pt,draw=black!60,thick,align=center,minimum width=3.0cm,minimum height=1.25cm,text width=2.8cm,inner sep=3pt},
  data/.style={box,fill=blue!10},
  train/.style={box,fill=orange!18},
  rel/.style={box,fill=green!14},
  arr/.style={-{Stealth[length=2.2mm]},thick,black!70},
  lab/.style={font=\sffamily\bfseries\scriptsize,text=black!60}
]
\node[data] (a) {\textbf{1. Printed books}\\142 novels and short stories};
\node[data,right=0.5cm of a] (b) {\textbf{2. Image enhancement}\\PDF to images; OpenCV CLAHE + Otsu};
\node[data,right=0.5cm of b] (c) {\textbf{3. OCR}\\Tesseract (\texttt{snd})};
\node[data,right=0.5cm of c] (d) {\textbf{4. Dialogue filter}\\quotes, question marks, dashes, keywords};
\node[data,right=0.5cm of d] (e) {\textbf{5. LLM processing}\\Gemini: clean, translate, label (JSON)};
\node[data,below=1.0cm of e] (f) {\textbf{6. Quality control}\\drop invalid, de-duplicate, fix Unicode ghosts};
\node[data,left=0.5cm of f] (g) {\textbf{7. Split and balance}\\stratified split; up-sample minority classes};
\node[train,left=0.5cm of g] (h) {\textbf{8. LoRA fine-tuning}\\NLLB-200 1.3B, $r{=}32$, $\alpha{=}64$};
\node[train,left=0.5cm of h] (i) {\textbf{9. Evaluation}\\SacreBLEU; epoch selection};
\node[rel,left=0.5cm of i] (j) {\textbf{10. Release}\\HF Hub model, dataset, Gradio demo};
\foreach \s/\t in {a/b,b/c,c/d,d/e,e/f,f/g,g/h,h/i,i/j} \draw[arr] (\s) -- (\t);
\node[lab,above=0.15cm of a.north west,anchor=south west] {DATA CONSTRUCTION};
\node[lab,below=0.15cm of h.south,anchor=north] {ADAPTATION};
\end{tikzpicture}}
\caption{End-to-end pipeline for conversational Sindhi-English machine translation, covering conversational data construction and preprocessing (blue), NLLB-200 model adaptation using LoRA (orange), and deployment and public release of the resulting translation system (green).}\label{fig:pipeline}
\end{figure*}
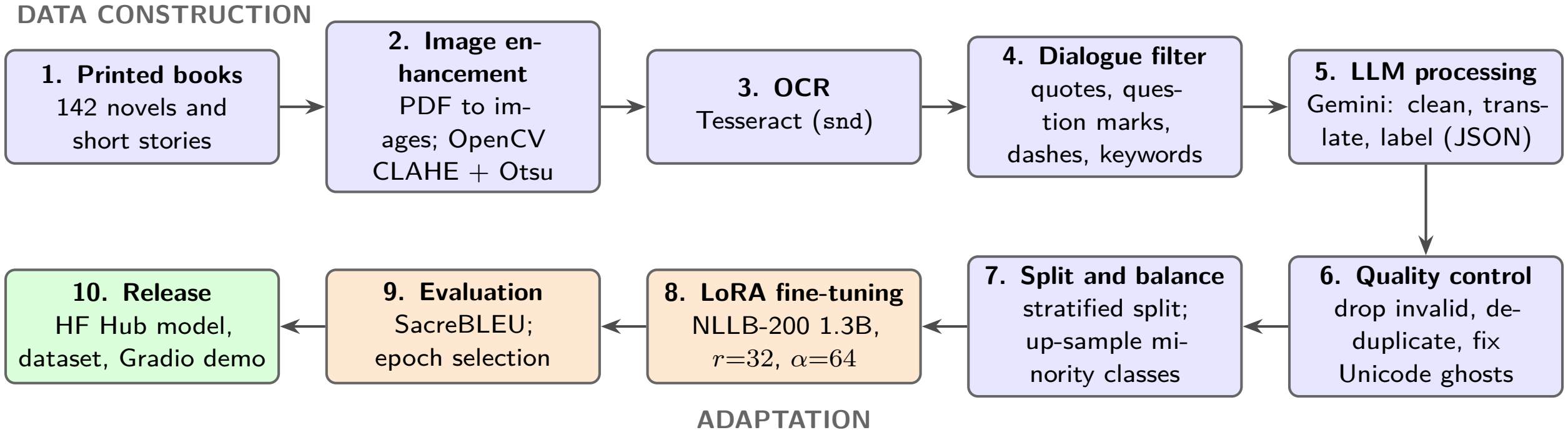

\Cref{fig:pipeline} summarizes the full pipeline from printed books to a deployed translator.

\subsection{Imbalance handling}
 The category imbalance (\cref{fig:cat}) could bias the model toward literary phrasing and undermine our goal of conversational translation. We therefore first performed a stratified split to ensure that every category was represented in the training, validation, and test sets. We then up-sampled the minority categories (greetings, shopping, travel, phone\_conversation, education, health, and work) \textbf{in the training set only}, resampling with replacement to a minimum of 500 instances per category. The resulting training set was shuffled using a fixed random seed (42). The validation and test sets were kept unchanged and were not subjected to any up-sampling or resampling.
 
\subsection{Base model}

NLLB-200 1.3B, a multilingual Transformer encoder--decoder model intended for machine translation across 200 languages~\citep{nllb2024scaling,vaswani2017attention}, is our foundation model. In full precision (FP32)~\citep{nllb2024scaling}, the 1.3B-parameter checkpoint takes up about 5.5~GB. In our testing, full-parameter fine-tuning of the model surpassed the available GPU capacity, leading to out-of-memory (OOM) issues even though an NVIDIA T4 GPU offers 16~GB of GPU memory.

\subsection{LoRA adaptation}
We therefore used Low-Rank Adaptation (LoRA)~\citep{hu2022lora} through the Hugging Face \texttt{transformers} and \texttt{peft} libraries~\citep{wolf2020transformers,peft2022}. LoRA adapters were attached to the attention projections (\texttt{q\_proj}, \texttt{k\_proj}, \texttt{v\_proj}, and \texttt{out\_proj}) and the feed-forward layers (\texttt{fc1} and \texttt{fc2}), with rank $r=32$, scaling factor $\alpha=64$, and dropout rate of 0.05 (\cref{tab:lora}). Only the low-rank adapter parameters were updated during training, while the pretrained base-model parameters remained frozen. This substantially reduced the number of trainable parameters and training memory requirements, enabling fine-tuning on an NVIDIA T4 GPU. Freezing the pretrained parameters also preserves the original model weights while allowing the adapters to learn the syntactic and stylistic characteristics of conversational Sindhi. Training was performed for 10 epochs.

\begin{table}[!htbp]
\centering
\caption{LoRA adaptation configuration.}
\label{tab:lora}
\small
\begin{tabular}{@{}ll@{}}
\toprule
Setting & Value\\
\midrule
Base model & NLLB-200 1.3B (\texttt{facebook/nllb-200-1.3B})\\
Adaptation method & LoRA (PEFT), \texttt{SEQ\_2\_SEQ\_LM}\\
LoRA rank $r$ & 32\\
LoRA scaling factor $\alpha$ & 64\\
LoRA dropout & 0.05\\
Target modules & \texttt{q\_proj}, \texttt{k\_proj}, \texttt{v\_proj}, \texttt{out\_proj}, \texttt{fc1}, \texttt{fc2}\\
Hardware & Single NVIDIA T4 GPU\\
Training epochs & 10\\
Evaluation metric & SacreBLEU~\citep{post2018call}\\
\bottomrule
\end{tabular}
\end{table}

\section{Experiments and Results}\label{sec:results}
\subsection{Evaluation}
We evaluate with SacreBLEU~\citep{post2018call}, a standardized implementation of BLEU~\citep{papineni2002bleu}, on a held-out test set of conversational sentences. 

\subsection{Main results}
\Cref{tab:main} compares the unadapted and adapted models. Adaptation lifts SacreBLEU on the test set from 26.74 to 53.90, an absolute gain of $+27.16$ points. The adapted model also scores 70.94 on the training set; the 17-point gap to the test score indicates that the model fits its training data considerably better than unseen data (see \cref{sec:limits}).

\begin{table}[!htbp]
\centering
\caption{SacreBLEU for Sindhi$\to$English translation.}\label{tab:main}
\small
\begin{tabular}{@{}llc@{}}
\toprule
Model & Evaluation set & SacreBLEU\\
\midrule
NLLB-200 1.3B (unadapted) & test & 26.74\\
\textbf{Sindhi-NLLB 1.3B (LoRA, ours)} & test & \textbf{53.90}\\
\textbf{Sindhi-NLLB 1.3B (LoRA, ours)} & training & 70.94\\
\midrule
Improvement on test set & & $+27.16$\\
\bottomrule
\end{tabular}
\end{table}

\subsection{Training Dynamics and Checkpoint Selection}
\begin{figure}[!htbp]
  \centering
  \begin{subfigure}[t]{0.83\linewidth}\centering
    \includegraphics[width=\linewidth]{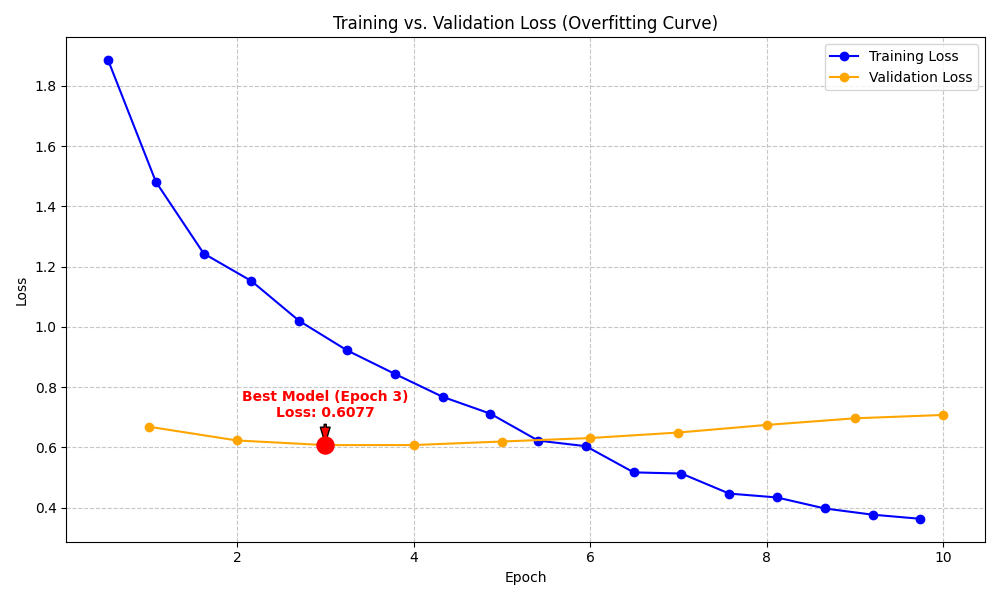}\caption{Training and validation loss}
  \end{subfigure}\\[4pt]
  \begin{subfigure}[t]{0.83\linewidth}\centering
    \includegraphics[width=\linewidth]{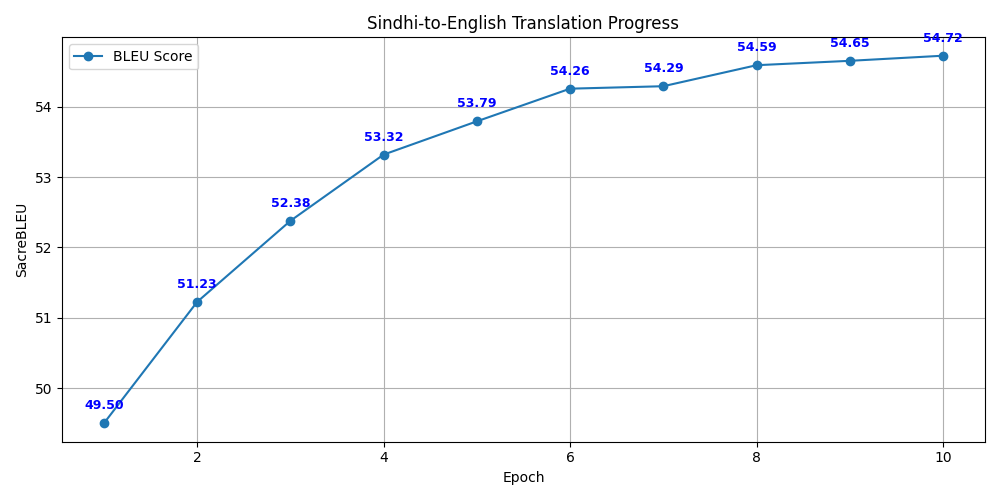}\caption{SacreBLEU per epoch}
  \end{subfigure}
  \caption{Training behaviour across epochs. Validation loss reaches its minimum at epoch~3 (0.6077), whereas SacreBLEU continues to improve, leading to the selection of the epoch-4 checkpoint.}
\label{fig:curves}
\end{figure}

\Cref{fig:curves}a shows the training and validation loss curves. The validation loss reaches its minimum of 0.6077 at epoch~3 and remains approximately unchanged at epoch~4 before increasing gradually thereafter, while the training loss continues to decrease, indicating a typical pattern of overfitting. In contrast, SacreBLEU continues to improve across the subsequent epochs (\cref{fig:curves}b and \cref{tab:epochs}), increasing from 52.38 at epoch~3 to 53.32 at epoch~4. Because this improvement is noticeable, we retained the epoch-4 checkpoint as the final model rather than the epoch-3 checkpoint with the lowest validation loss.

\begin{table}[!htbp]
\centering
\caption{Per-epoch SacreBLEU scores corresponding to the values shown in \cref{fig:curves}b.}
\label{tab:epochs}
\small
\begin{tabular}{@{}lcccccccccc@{}}
\toprule
Epoch & 1 & 2 & 3 & 4 & 5 & 6 & 7 & 8 & 9 & 10\\
\midrule
SacreBLEU & 49.50 & 51.23 & 52.38 & 53.32 & 53.79 & 54.26 & 54.29 & 54.59 & 54.65 & 54.72\\
\bottomrule
\end{tabular}
\end{table}

\subsection{Qualitative analysis}
Beyond the metric, a head-to-head comparison shows improvements in structural
integrity and contextual nuance. For the emotionally loaded sentence
\includegraphics[width=0.21\linewidth]{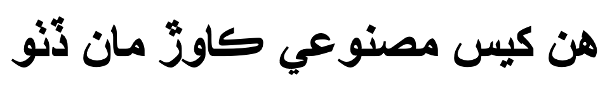},
``Hin khees masnui kawr man didho''
the base model produced the stiff, unnatural phrase
``\emph{She saw him with artificial wrath},''
whereas the adapted model produced
``\emph{He looked at him with artificial anger},''
which better captures the human element of the sentence.

\subsection{Deployment}\label{sec:availability}
\begin{figure}[!htbp]
  \centering
  \begin{subfigure}[t]{0.49\linewidth}\centering
    \includegraphics[width=\linewidth]{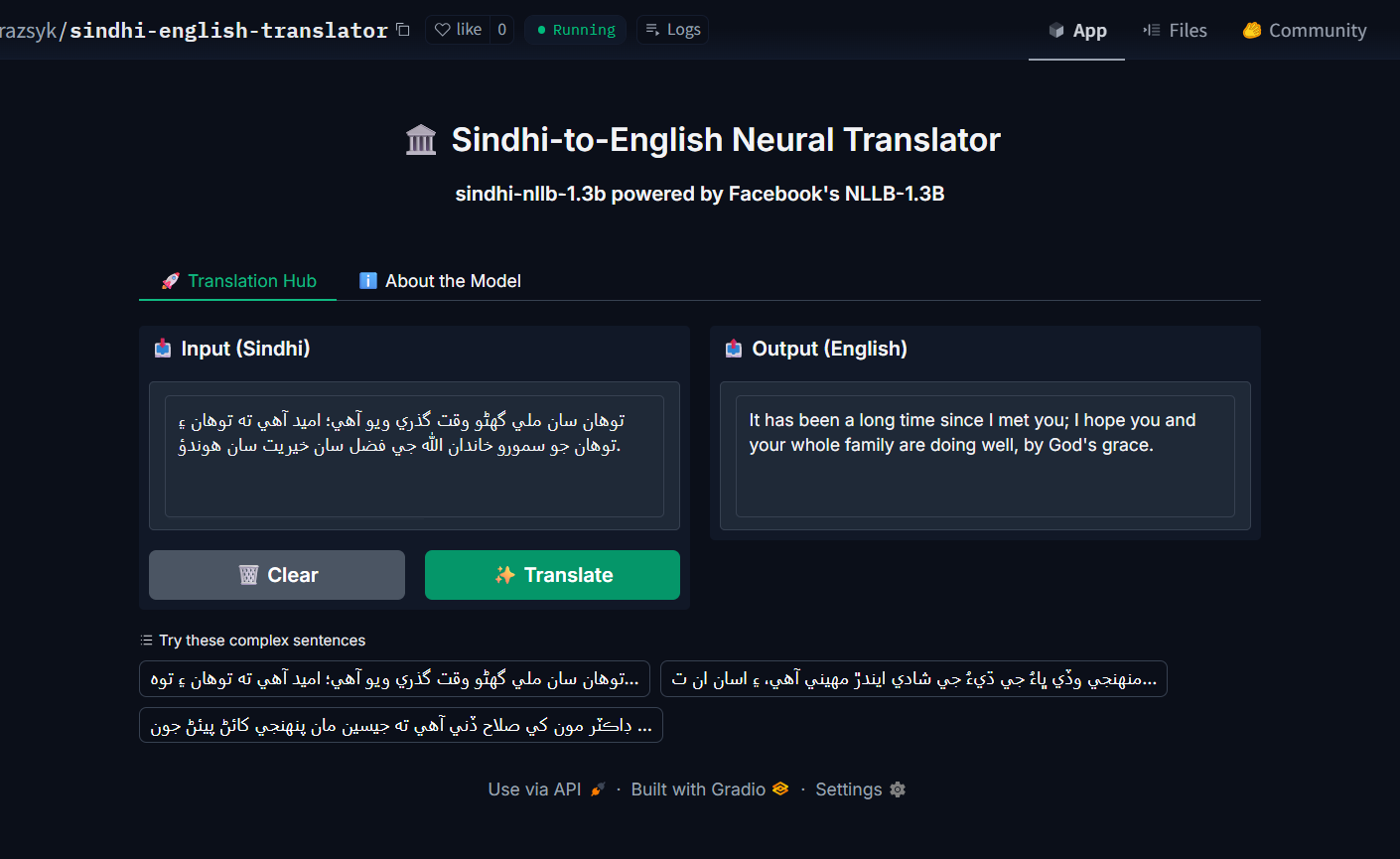}\caption{Translation tab}
  \end{subfigure}\hfill
  \begin{subfigure}[t]{0.49\linewidth}\centering
    \includegraphics[width=\linewidth]{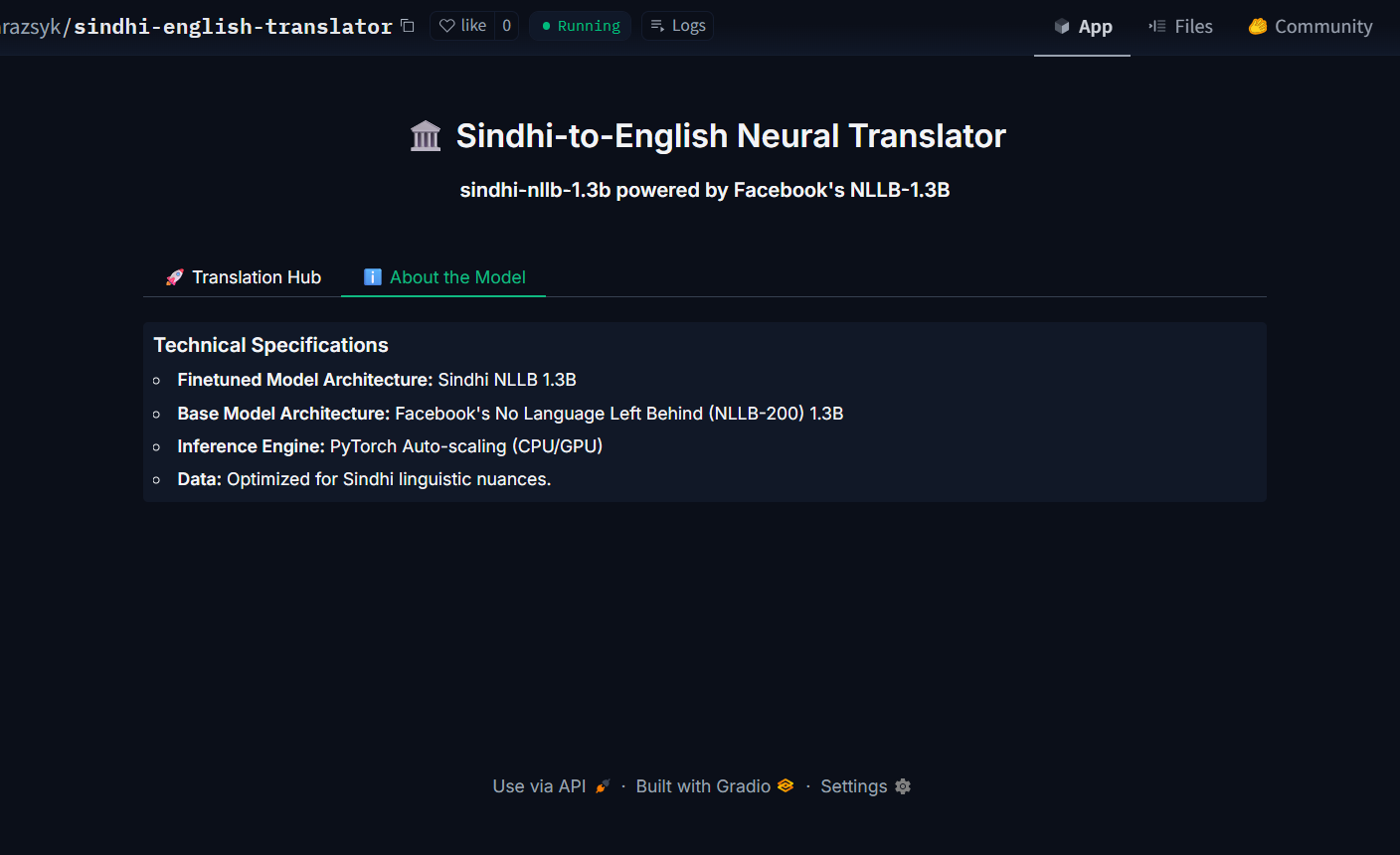}\caption{Model information tab}
  \end{subfigure}
  \caption{Gradio demo of the Sindhi-to-English translator.}\label{fig:demo}
\end{figure}

We pushed the adapted weights to the Hugging Face Hub and built an inference demo with Gradio~\citep{abid2019gradio}. The interface is responsive and mobile-friendly, with custom CSS, example sentences and an ``About the model'' tab listing the architecture (\cref{fig:demo}).
The artifacts are public: the model~\citep{shaikh2026model}, the demo~\citep{shaikh2026demo} and the corpus~\citep{shaikh2026corpus}.

\section{Limitations and Challenges}\label{sec:limits}
\begin{itemize}
  \item \textbf{OCR and data scarcity:} Tesseract struggled with the Arabic-based Sindhi script, which required aggressive image pre-processing (CLAHE and thresholding) and an automated loop to extract legible text at scale.
  
  \item \textbf{API bottlenecks:} Generating English references with the Gemini API produced frequent 503 errors and rate limiting because of server demand, so data synthesis ran only at off-peak hours.
  
  \item \textbf{Hardware limits:} Training a 1.3B-parameter model caused out-of-memory errors on T4 GPUs, which restricted us to LoRA on selected layers rather than a full-network update.
  
  \item \textbf{Silver-standard references:} English sides were produced by an LLM from OCR-corrected text, and the test set was built the same way; scores therefore measure agreement with the LLM's translations, not with independent human translations, and may over- or under-state true quality. A human-translated test subset would strengthen the evaluation.
  
  \item \textbf{Generalization gap and scope:} The 17-point gap between training (70.94) and test (53.90) scores, the rising validation loss, and the literary origin of 70\% of the data suggest that results on other conversational registers, such as social media or spoken dialogue, may be lower.
\end{itemize}

\section{Conclusion and Future Work}\label{sec:conclusion}
This work addresses the gap between formal, web-crawled Sindhi machine-translation data and everyday conversational Sindhi. We constructed a conversational parallel corpus through OCR extraction from 142 books, followed by LLM-assisted cleaning and Unicode standardization, and adapted the 1.3B-parameter NLLB-200 model using LoRA. This adaptation substantially improved Sindhi-to-English translation quality, increasing SacreBLEU from 26.74 to 53.90 and producing more appropriate translations of conversational and idiomatic inputs. The resulting system has also been deployed as a public web application, providing a practical translation resource for Sindhi speakers and researchers.

Despite these improvements, the corpus remains limited in its coverage of contemporary conversational language, particularly social-media expressions, informal chats, slang, code-switching, and culturally specific idioms. Future work should therefore expand the corpus with naturally occurring conversational data and develop targeted examples for ambiguous and culturally dependent expressions. A more comprehensive human evaluation, including adequacy, fluency, cultural appropriateness, and error analysis, is also needed to complement automatic metrics. Incorporating structured user feedback could further support iterative corpus improvement and model adaptation. Beyond machine translation, the context-labelled corpus provides a foundation for related Sindhi NLP research, including conversational intent classification, instruction tuning, dialogue systems, language modelling for speech technologies, cross-lingual representation learning, and benchmarking of future Sindhi translation systems.

\section*{Acknowledgments}
This work was carried out as part of the NLP internship programme (batch 2026) at Sologen-AI (Pvt) Ltd.

\bibliographystyle{unsrtnat}
\bibliography{references}


\end{document}